\documentclass[11pt]{article}
\PassOptionsToPackage{table}{xcolor}
\usepackage[preprint]{acl}
\usepackage{times}
\usepackage{latexsym}
\usepackage[T1]{fontenc}
\usepackage[utf8]{inputenc}
\usepackage{microtype}
\usepackage{inconsolata}
\usepackage{amsmath,amssymb,amsfonts}
\usepackage{booktabs}
\usepackage{array}
\usepackage{graphicx}
\usepackage{algorithm}
\usepackage[noend]{algpseudocode}

\definecolor{rascblue}{HTML}{0072B2}
\definecolor{rascbg}{HTML}{E9F2FA}

\newcommand{\rasc}{RASC}
\newcommand{\taubench}{\mbox{$\tau^2$-bench}}
\newcommand{\pT}{\pi_{\mathrm{T}}}
\newcommand{\pD}{\pi_{\mathrm{D}}}
\newcommand{\Wset}{\mathcal{W}}
\newcommand{\CT}{C_{\mathrm{T}}}
\newcommand{\CD}{C_{\mathrm{D}}}
\newcommand{\ci}[2]{\,[\ensuremath{#1},\,\ensuremath{#2}]}
\algrenewcommand\algorithmiccomment[1]{\hfill{\color{gray}\small$\triangleright$~#1}}

\title{When to Skip the Target in LLM Agents:\\
Reversibility-Aware Speculative Cascade for Tool Execution}
\author{
  Zihe Song\textsuperscript{1} \quad Wenting Zhao\textsuperscript{2} \quad Ye Liu\textsuperscript{2} \quad Liangwei Yang\textsuperscript{2}\\
  \textbf{Weizhi Zhang\textsuperscript{1} \quad Yuanjie Zhu\textsuperscript{1} \quad Philip S. Yu\textsuperscript{1}}\\[4pt]
  {\normalsize \textsuperscript{1}Department of Computer Science, University of Illinois Chicago}\\
  {\normalsize \textsuperscript{2}Salesforce AI Research}\\
  {\normalsize \texttt{zsong29@uic.edu}}
}

\begin{document}
\maketitle

\begin{abstract}
Tool-using LLM agents query a large target model at every step. A speculative
cascade reduces this cost: a small draft model proposes each tool call, and when
its samples agree, the agent executes the call without querying the target.
Skipping the target, however, changes the trajectory, and in a stateful
environment some changes cannot be undone. We find that the accuracy cost of a
speculative cascade concentrates on irreversible actions: a confidence gate
allows drafted writes (message sends, record edits, order cancellations),
which make up about 30\% of the calls it offloads. We
propose \rasc{}, a reversibility-aware speculative cascade that defers every
drafted write to the target while still executing confident reads directly. On
two \taubench{} domains, \rasc{} improves task success over a confidence-only
cascade by 11.7 and 17.0 points under repeated execution, recovering 87--89\% of
the accuracy lost to skipping. On BFCL multi-turn, a rate-matched control shows
that the recovery depends on which steps are protected rather than how many, and
across five targets, skipping can help or hurt, with gains for our weak target and
losses for our strong target. A cost model identifies the drafting-cost requirement
for per-step savings.
\end{abstract}

\section{Introduction}
Tool-using LLM agents solve tasks through many rounds of reasoning and tool calls,
and a single task often requires many calls to a large \emph{target} model. Each
call sits on the path between the agent and its environment, so the target's latency
and cost grow with the length of the trajectory. Speculation reduces this overhead:
a cheap \emph{draft} model proposes the next action so that work can start before
the target responds~\citep{specactions2025,spechop2026,paste2026,spork2026}. Most
speculative tool execution keeps the target on every step and uses the draft's
proposal only when the target agrees, so it hides latency but leaves the target's
computation untouched. Reducing that computation requires a \emph{speculative
cascade}: when the draft is confident, the agent executes the draft's tool call and
skips the target; otherwise it defers to the target. Cascades are a standard way to
replace many of a large model's calls with a small model's~\citep{frugalgpt2023,
routellm2024,speccascades2024}, and agents are a natural fit, since many of their
steps are routine lookups.

Skipping the target changes the trajectory: the agent executes the draft's call,
and in a stateful environment a wrong call propagates through every later step.
Not all wrong calls are equal, however. Consider a customer-service agent that must
cancel one of a user's orders. If the draft confidently looks up the wrong order,
the agent sees the result and looks up the right one at the next step. If the draft
confidently cancels the wrong order, the cancellation is executed, the environment
state changes, and the task fails, because success is judged on that state. Reads
return information that the agent can inspect and correct; writes change the state
and may not be reversible within the episode. Confidence gates are blind to this difference: a draft
that is confident about a write is executed exactly like a draft that is confident
about a read.

\begin{figure*}[t]\centering
\includegraphics[width=\textwidth]{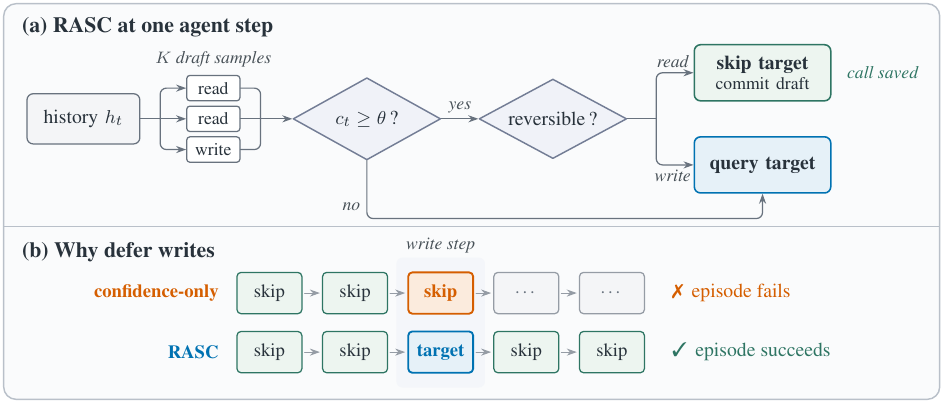}
\caption{\rasc{}. \textbf{(a)}~At each step the draft proposes an action $K$ times.
A confidence-only cascade commits the draft's action and skips the target whenever
the samples agree ($c_t\ge\theta$). \rasc{} adds a second check that defers drafted
writes to the target, while confident reads still skip it. \textbf{(b)}~A confident
but wrong write that skips the target changes the environment state and derails the
episode; \rasc{} routes the write to the target and keeps offloading the surrounding
reads.}
\label{fig:overview}
\end{figure*}

We propose \textbf{\rasc{}} (\textbf{R}eversibility-\textbf{A}ware
\textbf{S}peculative \textbf{C}ascade), which adds this distinction to the gate.
\rasc{} executes confident reads directly and defers every drafted write to the
target (Figure~\ref{fig:overview}). It needs no training and adds no model
calls to the confidence gate: it reads each tool's read/write type, which \taubench{} annotates
natively~\citep{tau2bench2025} and tool protocols such as MCP expose as
metadata~\citep{mcp2025}, and it composes with any confidence signal. We
instantiate the confidence signal with self-consistency over $K$ draft
samples~\citep{selfconsistency2023}.

We study three questions on BFCL multi-turn~\citep{bfcl2025} and two \taubench{}
domains, using matched controls that isolate each design choice: when skipping the
target hurts, where the accuracy cost comes from and whether deferring writes
recovers it, and whether the result holds across benchmarks, label sources, and gate
settings. With our weak target, a confidence-only cascade improves task success
($+8.0$ points), and the gain comes from the gate's step selection; with a strong
target, it costs up to 9.5 points. This cost is carried by writes, which make up
about 30\% of the offloaded steps. Deferring them recovers most of the loss:
\rasc{} improves task success over the confidence-only cascade by 6.0--11.5 points
on BFCL and by 11.7 and 17.0 points on \taubench{} retail and airline, with point
estimates within 2 points of the target-only agent wherever \rasc{} is evaluated. Protecting a random set of
steps of the same size recovers nothing, and protecting the hardest reads recovers
less than half. Our contributions are:
\begin{itemize}
\item An analysis of where the accuracy cost of a speculative cascade for tool
execution comes from: it varies across draft--target pairs and, when present,
concentrates on writes that confidence alone does not exclude.
\item \rasc{}, a training-free gate that defers drafted writes to the target and
composes with any confidence signal.
\item Evidence from matched controls on two benchmarks, with repeated executions on
\taubench{}, that \rasc{} recovers at least 80\% of the accuracy lost to skipping
while still offloading 44--56\% of steps on BFCL, together with a cost model that
states the drafting-cost requirement for per-step savings.
\end{itemize}

\section{Related Work}
\paragraph{Speculative decoding and relaxed verification.}
Speculative decoding~\citep{specdecoding2023,chen2023accelerating} lets a draft
propose tokens that the target verifies in parallel, preserving the target's output
distribution. A line of work trades exactness for speed. BiLD~\citep{bild2023} lets
the small model generate alone and falls back to the large model only when the small
model is unsure, and other methods accept drafts that a judge, a reward model, or the
large model itself deems good enough rather than identical to the target's
output~\citep{judgedecoding2025,rsd2025,specreason2025}. \rasc{} brings this regime
to agent actions, where the cost of an accepted error depends on whether the action
can be undone.

\paragraph{Speculation for agents.}
Agent-level speculation predicts the next action or tool call so that it can run
while the target deliberates, and keeps the work only if the target
agrees~\citep{specactions2025,spechop2026,isp2024}. Serving systems launch predicted
tool calls early in the same way~\citep{paste2026,spork2026}.
SWAN~\citep{swan2026} can answer a narrower call exactly from a broader
speculative result, preserving the observation the agent would receive under
serial execution. Recent systems relax
verification, committing several pre-executed draft steps once the target confirms
the first~\citep{smc2026} or accepting drafted actions based on the large model's
confidence~\citep{dualspec2026}. \rasc{} targets the regime in which the target is
skipped on confident steps, which is what reduces target computation.

\paragraph{Cascades and routing.}
Cascades invoke a larger model only when a deferral rule flags an input as
hard~\citep{frugalgpt2023,automix2024}, with analyses of when confidence suffices for
deferral~\citep{cascadedeferral2023}, distribution-free
guarantees~\citep{conformalcascade2026}, and analyses of when escalating to a larger
model pays off~\citep{escalation2026}; \citet{speccascades2024} implement
token-level deferral with speculative decoding. Routers choose a model per
query~\citep{routellm2024,hybridllm2024}, and recent work routes within multi-turn
agents~\citep{swerouter2026,oracle2026}. These methods decide from confidence or
predicted quality. \rasc{} adds the action's reversibility to the deferral rule, a
signal that matters once actions change a shared environment state, and it combines
with any of these confidence signals.

\paragraph{Reversibility in agents.}
Reversibility and transactional tool use have been studied as safety mechanisms for
agents~\citep{atomix2026,revisable2026,toolemu2023}, and speculation systems treat
reversibility as a precondition: \citet{specactions2025} limit speculation to
settings where mispredictions are reversible, SPORK speculates only on read-only
tools~\citep{spork2026}, and SMC rejects irreversible calls by API
name~\citep{smc2026}.
SpecMem~\citep{specmem2026} uses a side-effect gate to defer irreversible
tool calls until the target verifies them during memory-based speculative
decoding. We show that reversibility also governs accuracy: the
accuracy cost of skipping the target concentrates on irreversible actions, and
deferring them recovers it.

\section{RASC: Reversibility-Aware Speculative Cascade}
\label{sec:method}
\paragraph{Speculative cascade for tool execution.}
An agent solves a task over steps $t=1,2,\dots$. At step $t$, a policy maps the
interaction history $h_t$ to an action $a_t$, either a tool call or a message to
the user, which is executed in a stateful environment. The target model $\pT$
defines the reference agent, which queries $\pT$ at every step. A speculative
cascade adds a draft model $\pD$ and a binary gate $g_t$. At each step, it draws $K$
samples $\hat a_t^{(1)},\dots,\hat a_t^{(K)}\sim\pD(\cdot\mid h_t)$ and groups them
by a canonical signature (the tool name and its arguments with sorted keys). Let
$\hat a_t$ be the most frequent action and $c_t\in\{1/K,\dots,1\}$ the fraction of
samples that agree with it. If $g_t=1$, the agent executes $\hat a_t$ without
querying the target, and we call the step \emph{offloaded}; otherwise it executes
$a_t\sim\pT(\cdot\mid h_t)$. The offload rate $\rho$ is the fraction of offloaded
steps. The standard gate uses confidence alone:
\begin{equation}
g_t^{\mathrm{conf}}=\mathbf{1}[c_t\ge\theta].
\label{eq:conf}
\end{equation}
With $K=3$, the threshold $\theta=1$ requires unanimous samples, $\theta=2/3$ a
majority, and $\theta=1/3$ offloads every step. Speculation thus happens at the level
of tool execution: what the cascade commits is a complete tool call that the
environment executes, not a token as in token-level cascades~\citep{speccascades2024}.

\paragraph{Where the accuracy cost comes from.}
Two factors help explain the accuracy effect: draft--target differences on
offloaded steps and the downstream consequences of those differences. The first
depends on the draft--target pair, and confidence aims to select steps on which the
draft is reliable. The second depends on the action. A read, such as listing files or
fetching an order, only returns information: if it is wrong, the agent observes the
result and can issue another call. A write, such as sending a message, editing a
ticket, or cancelling an order, changes the environment state. The agent generally
cannot restore that state within the episode, and benchmarks such as BFCL and
\taubench{} judge task success on it, so a wrong write usually fails the task. We call these actions irreversible and denote the set of write tools by
$\Wset$. The confidence gate in Eq.~\eqref{eq:conf} acts only on the first factor and
treats reads and writes alike.

\paragraph{The \rasc{} gate.}
\rasc{} acts on the second factor by adding the action's reversibility to the gate:
\begin{equation}
g_t^{\mathrm{RASC}}=\mathbf{1}[c_t\ge\theta]\cdot\mathbf{1}[\hat a_t\notin\Wset],
\label{eq:rasc}
\end{equation}
where $\hat a_t\notin\Wset$ means that $\hat a_t$ does not call a tool in $\Wset$.
\rasc{} therefore executes confident reads directly and defers every drafted write
to the target, whatever the draft's confidence (Algorithm~\ref{alg:rasc}). The write
set comes from tool metadata: \taubench{} labels every tool as \texttt{READ} or
\texttt{WRITE}, MCP exposes \texttt{readOnlyHint} and \texttt{destructiveHint}
annotations~\citep{mcp2025}, and for BFCL, which has no such labels, we label tools
by name (Appendix~\ref{app:impl}).

\begin{algorithm}[t]
\caption{One agent step with \rasc{}.}
\label{alg:rasc}
\small
\begin{algorithmic}[1]
\Require history $h_t$; draft $\pD$; target $\pT$; samples $K$; threshold $\theta$; write set $\Wset$
\State draw $\hat a_t^{(1)},\dots,\hat a_t^{(K)}\sim\pD(\cdot\mid h_t)$
\State $\hat a_t\gets$ most frequent action; $c_t\gets$ its share of the samples
\If{$c_t\ge\theta$ \textbf{and} $\hat a_t\notin\Wset$}
  \State execute $\hat a_t$ \Comment{offload: skip the target}
\Else
  \State execute $a_t\sim\pT(\cdot\mid h_t)$ \Comment{defer to the target}
\EndIf
\end{algorithmic}
\end{algorithm}

\paragraph{Properties.}
\rasc{} changes only which steps are eligible for offloading, which gives it three
useful properties. It needs no training data and no extra model calls, since a
tool's type is known before the call executes. It composes with any confidence
signal or learned router, because the reversibility check applies after the
confidence decision. And it trades offloads for accuracy in a predictable way: it
offloads exactly the confident reads and protects the confident writes, which make up
20--24\% of all steps on BFCL (\S\ref{sec:writes}).

\paragraph{When offloads become speedups.}
Offloads save target calls, but the gate costs $K$ draft samples at every step. Let
$\CT$ be the cost of one target call and $\CD(K)$ the cost of drafting $K$ samples.
In a simplified model with constant call costs, a step at offload rate $\rho$ costs
$\CD(K)+(1-\rho)\,\CT$ in expectation, so the modeled per-step speedup is
\begin{equation}
S=\frac{\CT}{\CD(K)+(1-\rho)\,\CT},
\label{eq:speedup}
\end{equation}
and $S>1$ exactly when $\CD(K)<\rho\,\CT$: drafting must cost less than the target
computation that the offloads save. This condition applies to model latency or
monetary cost; end-to-end savings also depend on trajectory length and other
overheads, including tool execution.

\section{Experimental Setup}
\label{sec:setup}
\paragraph{Benchmarks.}
BFCL multi-turn~\citep{bfcl2025} evaluates function calling over multi-turn user
requests; we use its 200 base tasks, which span file-system, messaging,
social-media, ticketing, trading, travel, and vehicle-control APIs, and its state- and
response-based success check. \taubench{}~\citep{tau2bench2025} pairs the agent with
an LLM-simulated user who has a goal and a profile; we use the complete base task sets of
its retail (114 tasks) and airline (50 tasks) domains, and a task counts as solved
when its reward is 1.
\taubench{} annotates every tool as \texttt{READ} or \texttt{WRITE}, and we use these
labels as $\Wset$. Table~\ref{tab:setup} summarizes the settings.

\begin{table*}[t]
\centering\small
\setlength{\tabcolsep}{5pt}
\begin{tabular}{@{}lllllc@{}}
\toprule
Benchmark & Tasks & Target (success alone) & Draft & Serving & Runs\\
\midrule
BFCL multi-turn & 200 & Gemma-4-31B (80.0\%) & Gemma-4-26B-A4B & SGLang & 1\\
 & 200 & GPT-4.1-mini (46.0\%) & GPT-4.1-nano & API & 1\\
 & 200 & GPT-5 (53.0\%), GPT-4o (68.0\%) & GPT-4.1-nano & API & 1\\
 & 100 & GPT-4.1 (45.0\%) & GPT-4.1-nano & API & 1\\
\midrule
\taubench{} & 114 / 50 & GPT-4.1 (retail 74.6\%) & GPT-4.1-nano & API & 3\\
\bottomrule
\end{tabular}
\caption{Main experimental settings (\taubench{}: retail / airline tasks; runs per task).
Write labels come from tool names on BFCL and from
the benchmark's \texttt{READ}/\texttt{WRITE} annotations on \taubench{}, where
GPT-4.1 also simulates the user. Gemma-4-31B is the strong target and GPT-4.1-mini
the weak target; the remaining GPT targets complete the target-strength sweep.}
\label{tab:setup}
\end{table*}

\paragraph{Models.}
On BFCL we study two draft--target pairs. The strong target is Gemma-4-31B (80.0\%
task success on its own) with the draft Gemma-4-26B-A4B, both served locally with
SGLang~\citep{sglang2024}; the weak target is GPT-4.1-mini (46.0\%) with the draft
GPT-4.1-nano~\citep{gpt41blog2025}. To vary target strength, we also pair the
GPT-4.1-nano draft with GPT-4.1 (45.0\%), GPT-5 (53.0\%), and GPT-4o
(68.0\%)~\citep{gpt5card2025,gpt4o2024}. On \taubench{}, the target is GPT-4.1, the
draft GPT-4.1-nano, and GPT-4.1 also simulates the user; the target-only agent solves
74.6\% of retail tasks. Drafts are sampled $K=3$ times at temperature 0.7, and
targets decode at temperature 0.

\paragraph{Policies and controls.}
We compare the target-only agent, the confidence-only cascade
(Eq.~\eqref{eq:conf}), and \rasc{} (Eq.~\eqref{eq:rasc}) at the unanimous and
majority thresholds and with $K=2$. Three controls isolate the design choices.
\emph{Random offload} skips the target on random steps at the confidence gate's
offload rate, testing whether the gate's selection matters. \emph{Placebo protection}
withholds random confident steps at \rasc{}'s protection rate, testing whether it
matters which steps are protected. \emph{Difficulty-matched protection} withholds the
confident reads with the longest arguments at \rasc{}'s rate, testing whether writes
matter only because they are harder. We implement the cascade inside each
benchmark's agent loop and keep the benchmarks' prompts and tool schemas unchanged.

\paragraph{Evaluation.}
We report task success and its paired change $\Delta$ relative to the target-only
agent on the same tasks, in percentage points, with 90\% task-level bootstrap
confidence intervals~\citep{miller2024}. In the main BFCL experiments, each condition is run once and
$p$-values come from McNemar's test. On \taubench{}, the simulated user makes
episodes stochastic~\citep{noisefloor2026}, so each condition is run three times per
task, outcomes are averaged within each task, and $p$-values come from a task-level
paired permutation test. We call a difference practically large when its interval
lies beyond a margin of $\delta=5$ points~\citep{lakens2018}. Appendix~\ref{app:stats}
details the procedure.

\section{Results}
\begin{table}[t]
\centering\small
\setlength{\tabcolsep}{3.4pt}
\begin{tabular}{@{}lcccc@{}}
\toprule
 & \multicolumn{2}{c}{Offloaded steps} & Success & \rasc{}\\
\cmidrule(lr){2-3}
Policy & all (\%) & writes (\%) & (\%) & gain\\
\midrule
Target-only & 0 & -- & 80.0 & --\\
\midrule
\multicolumn{5}{@{}l}{\emph{Unanimous gate} ($K{=}3$, $\theta{=}1$)}\\
\hspace{0.6em}Confidence-only & 66 & 31 & 72.5 & $+6.0^{*}$\\
\hspace{0.6em}Placebo & 46 & 34 & 71.5 & $+7.0^{**}$\\
\rowcolor{rascbg}\hspace{0.6em}\rasc{} & 44 & 0 & \textbf{78.5} & --\\
\midrule
\multicolumn{5}{@{}l}{\emph{Majority gate} ($K{=}3$, $\theta{=}2/3$)}\\
\hspace{0.6em}Confidence-only & 80 & 29 & 70.5 & $+11.5^{***}$\\
\rowcolor{rascbg}\hspace{0.6em}\rasc{} & 56 & 0 & \textbf{82.0} & --\\
\midrule
\multicolumn{5}{@{}l}{\emph{Two-sample gate} ($K{=}2$, $\theta{=}1$)}\\
\hspace{0.6em}Confidence-only & 71 & 31 & 72.5 & $+8.0^{**}$\\
\rowcolor{rascbg}\hspace{0.6em}\rasc{} & 49 & 0 & \textbf{80.5} & --\\
\bottomrule
\end{tabular}
\caption{BFCL multi-turn with the strong target Gemma-4-31B (200 tasks).
\emph{Offloaded steps}: share of all steps that skip the target, and share of
offloaded steps that are writes. \emph{\rasc{} gain}: paired improvement of \rasc{}
over the row in task success, in points ($^{*}p<0.05$, $^{**}p<0.01$,
$^{***}p<0.001$). Placebo withholds random confident steps at \rasc{}'s rate.}
\label{tab:bfcl}
\end{table}

\subsection{When Does Skipping the Target Hurt?}
\label{sec:target}
\begin{figure*}[t]\centering
\includegraphics[width=\textwidth]{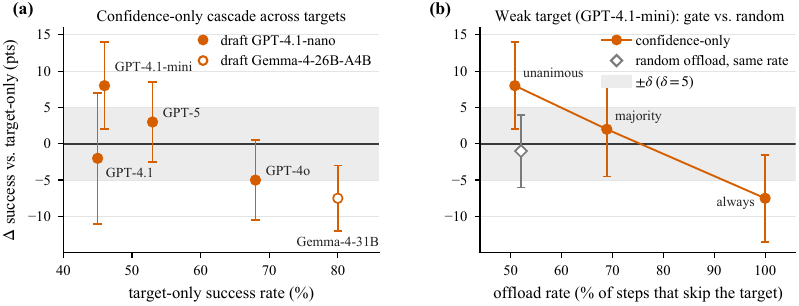}
\caption{When skipping the target hurts. \textbf{(a)}~Paired change in task
success of the confidence-only cascade (unanimous gate) relative to the target-only
agent, plotted against the target's own success rate: our weak target gains while
our strong target loses. \textbf{(b)}~With the weak target
GPT-4.1-mini, confidence-selected offloads gain while random offloads at the same
rate do not, and the gain disappears as the gate becomes less selective. Error bars:
90\% CI; shaded band: $\pm\delta$ with $\delta=5$.}
\label{fig:target}
\end{figure*}

Figure~\ref{fig:target} shows that the effect of a confidence-only cascade depends
on the target. With the weak target GPT-4.1-mini, the unanimous gate offloads 51\%
of steps and raises task success by 8.0 points (90\% CI\ci{+2.0}{+14.0}, $p=0.04$).
With the strong target Gemma-4-31B, the same gate offloads 66\% of steps and lowers
task success by 7.5 points\ci{-12.0}{-3.0} ($p=0.008$), and the majority gate by
9.5 points ($p=0.003$). Across five targets, the effect moves from a gain to a loss
as the target gets stronger (Figure~\ref{fig:target}a): the three weakest targets
(45--53\% on their own) show no significant loss, with effects from $-2.0$ to $+8.0$
points, while GPT-4o (68\%) loses 5.0 points and Gemma-4-31B (80\%) loses 7.5.
This is a qualitative trend, not a monotonic law: GPT-4.1 and GPT-4.1-mini have
similar standalone success but different skipping effects. The relevant quantity is
the draft--target relationship on the steps selected by the gate.

\paragraph{The gain comes from the gate's selection.}
Offloading the same 51\% of steps at random yields no gain ($-1.0$,\ci{-6.0}{+4.0}).
As the gate becomes less selective, the gain shrinks and then turns into a loss:
$+8.0$ points with the unanimous gate, $+2.0$ with the majority gate (69\% of steps
offloaded), and $-7.5$ when every step is offloaded (Figure~\ref{fig:target}b). With
a weak target, the draft's unanimous actions are more reliable than the target's on
the steps the gate selects, so the cascade can improve accuracy rather than merely
preserve it.

\paragraph{Confidence alone does not exclude writes.}
What confidence cannot see is how much an error at a given step would cost. Writes
make up 32\% of the steps that the unanimous gate offloads with the weak target,
against 23\% of the steps that random offloading selects at the same rate, and in
every confidence-only run, writes make up 23--34\% of the offloads
(Table~\ref{tab:bfclfull}). Confidence alone therefore leaves a substantial share
of writes to the draft.

\begin{figure*}[t]\centering
\includegraphics[width=\textwidth]{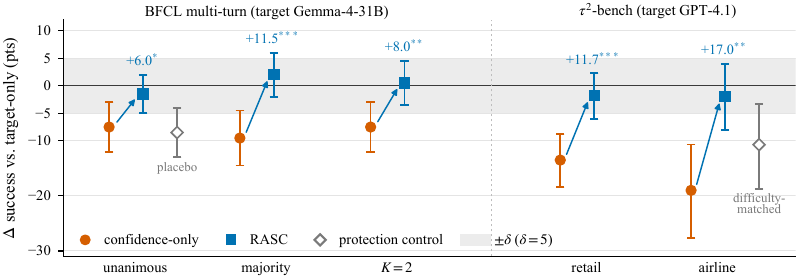}
\caption{\rasc{} across benchmarks. Paired change in task success relative to the
target-only agent (points, 90\% CI). Arrows mark \rasc{}'s paired gain over the
confidence-only cascade with the same gate ($^{*}p<0.05$, $^{**}p<0.01$,
$^{***}p<0.001$). Gray diamonds are protection controls at \rasc{}'s rate: placebo
(random confident steps) on BFCL and difficulty-matched (longest-argument reads) on
airline. \taubench{} results average three executions per task. Shaded band:
$\pm\delta$ with $\delta=5$.}
\label{fig:main}
\end{figure*}

\subsection{The Loss Is Carried by Writes}
\label{sec:writes}
\begin{figure}[t]\centering
\includegraphics[width=\columnwidth]{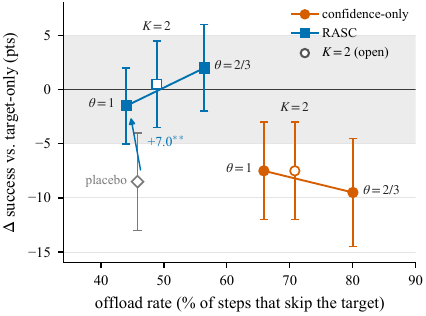}
\caption{Offload--accuracy trade-off on BFCL with the strong target. Each point is
one policy and gate setting (90\% CI); open markers use $K=2$. \rasc{}'s point
estimates remain near target-only while offloading 44--56\% of steps, and it
outperforms the placebo at a similar offload rate. Shaded band: $\pm\delta$ with $\delta=5$.}
\label{fig:tradeoff}
\end{figure}

In the strong-target setting, writes make up 31\% of the steps that the unanimous
confidence-only cascade offloads (Table~\ref{tab:bfcl}), and confident writes account
for 20--24\% of all steps. Deferring them turns a significant loss into a point
estimate within 2 points of the target-only agent at every gate setting
(Figure~\ref{fig:main}). With the unanimous gate, \rasc{} reaches 78.5\% task success
against 72.5\% for the confidence-only cascade, a paired gain of 6.0
points\ci{+2.0}{+10.5} ($p=0.036$). With the majority gate, it reaches 82.0\% against
70.5\%, a gain of 11.5 points\ci{+7.0}{+16.0} ($p<10^{-3}$) whose entire interval
lies above the 5-point margin. \rasc{} still offloads 44--56\% of steps, about
two-thirds of the confidence-only cascade's offloads. Figure~\ref{fig:tradeoff}
places each policy in the offload--accuracy plane: every \rasc{} point lies within
the margin, every confidence-only point lies below it, and at a similar offload rate
\rasc{} sits 7.0 points above the placebo.

\paragraph{Deferring writes supports a looser gate.}
Moving from the unanimous to the majority gate deepens the confidence-only loss from
7.5 to 9.5 points, as the offloaded writes grow from 20\% to 24\% of all steps. With
\rasc{},
the same move raises the offload rate from 44\% to 56\% with a task-success point
estimate close to target-only ($+2.0$,\ci{-2.0}{+6.0}). This suggests that deferring
writes can allow a looser confidence threshold while retaining similar observed
task success.

\paragraph{A stricter vote threshold still lets most writes through.}
In an additional comparison on the same 200 BFCL tasks, we fixed $K=3$
and required two votes for reads and all three for writes. This intermediate
gate offloaded 79.2\% of all steps, compared with 81.0\% for the majority
confidence-only gate in this comparison. Even with unanimity required for
writes, the gate offloaded 91.4\% of all steps classified as writes.
We observed no improvement in task success: the mean paired difference
relative to the majority gate was $-0.25$ percentage points
(90\% CI\ci{-2.5}{+2.0}).

\paragraph{What matters is which steps are protected.}
The placebo control withholds a random set of confident steps at \rasc{}'s rate
(46\% of steps offloaded) and recovers nothing ($-8.5$,\ci{-13.0}{-4.0}). \rasc{},
which withholds the writes, outperforms it by 7.0 points\ci{+3.0}{+11.0}
($p=0.009$) at a similar offload rate. The gain therefore comes from deferring the
right steps rather than from skipping the target less often.

\paragraph{The gain holds with fewer samples.}
With $K=2$, where both samples must agree, the confidence-only cascade offloads 71\%
of steps and still loses 7.5 points ($p=0.01$), while \rasc{} offloads 49\%, matches
the target-only agent ($+0.5$,\ci{-3.5}{+4.5}), and outperforms the confidence-only
cascade by 8.0 points\ci{+4.0}{+12.5} ($p=0.004$). The benefit of deferring writes
persists with two samples.

\subsection{Replication on \texorpdfstring{\taubench{}}{τ²-bench}}
\label{sec:tau2}
\taubench{} differs from BFCL in its domains, its simulated user, and its target
model, and its write labels come from the benchmark's own annotations rather than
from our tool-name rule. The confidence-only cascade loses 13.5 points on
retail\ci{-18.4}{-8.8} ($p<10^{-3}$) and 19.0 points on airline\ci{-27.7}{-10.7}
($p=0.001$); on retail, 31\% of its offloads are writes such as
\texttt{cancel\_pending\_order} and \texttt{modify\_pending\_order\_items}. \rasc{}
recovers 87\% and 89\% of these losses (Figure~\ref{fig:main}). It outperforms the
confidence-only cascade by 11.7 points on retail\ci{+7.0}{+16.4} ($p<10^{-3}$) and
by 17.0 points on airline\ci{+9.3}{+25.0} ($p=0.001$), with both intervals above the
5-point margin and both gains significant after Holm correction, with point estimates
within 2 points of the target-only agent ($-1.8$, $p=0.58$; $-2.0$, $p=0.72$). The
confidence-only loss and \rasc{}'s gain both exceed the margin for every margin from 3
to 6.5 points (Table~\ref{tab:tau2full}). The
benchmark's own labels thus reproduce the BFCL result, supporting its robustness
beyond our tool-name labeling rule.

\paragraph{Protecting hard reads recovers less of the loss.}
Writes carry longer arguments than reads (median 124 vs.\ 28 characters on retail
and 109 vs.\ 31 on airline), a common proxy for step difficulty. The
difficulty-matched control protects the confident reads with the longest arguments
at \rasc{}'s rate (11\% of steps protected and 20\% offloaded, against 12\% and 21\%
for \rasc{}). It still loses 10.7 points against the target-only
agent\ci{-18.7}{-3.3} ($p=0.04$) and recovers less than half of the confidence-only
loss, whereas protecting the writes leaves a gap of 2.0 points; \rasc{} exceeds the
control by 8.7 points\ci{+1.3}{+16.0}, but the direct permutation test is not
significant at the 5\% level ($p=0.09$). This suggests, without establishing, that
argument length alone does not explain the recovery.

\subsection{Efficiency}
\label{sec:efficiency}
Eq.~\eqref{eq:speedup} ties per-step model-cost savings to the drafting cost. \rasc{} adds no
model calls of its own, so its cost is that of the confidence signal: $K$ draft
samples per step. Under this model, \rasc{}'s BFCL offload rates of 44--56\% reduce
per-step cost when $K$ draft samples cost less than 44--56\% of a target call.
Using $K=2$ reduces the number of draft samples while preserving \rasc{}'s gain
(\S\ref{sec:writes}). The same model applies to monetary cost using the corresponding
draft and target prices. Our local Gemma pair, chosen to study a
strong target, sits outside the wall-clock regime: its draft is a mixture-of-experts
model with 25B total parameters, and its three samples cost 1.48 target calls per step
(Appendix~\ref{app:latency}), so at $K=3$ it saves target calls but not wall-clock
time.

\section{Discussion}
\label{sec:discussion}
\paragraph{Using \rasc{} in practice.}
Our results give a simple recipe for deploying a speculative cascade in a tool-using
agent.
First, defer writes: wherever \rasc{} was evaluated, its task-success point estimate
was within 2 points of the target-only agent, and on BFCL it retained about
two-thirds of the offloads. Second, consider relaxing the confidence threshold:
\rasc{}'s majority gate offloads more steps with similar observed task success
(\S\ref{sec:writes}). Third, use Eq.~\eqref{eq:speedup} to select a cheap enough
draft and $K$, and account for trajectory length when assessing end-to-end savings.
With a weak target, even a confidence-only cascade can pay off
(\S\ref{sec:target}).

\paragraph{Where the labels come from.}
\rasc{} needs only each tool's read/write type, which is known before any call is
made. Native annotations on \taubench{} and name-based labels on BFCL led to the same
conclusion, and tool protocols increasingly publish this metadata
(\texttt{readOnlyHint} and \texttt{destructiveHint} in MCP), so the gate can be
added to existing agents without changing their models. The same principle extends to
finer signals: writes in a transactional sandbox~\citep{atomix2026} could become
eligible for offloading when their effects can be reliably rolled back.

\paragraph{Efficiency and safety align.}
The steps that \rasc{} returns to the target are exactly the steps whose errors are
hardest to undo. Deferring them therefore serves two goals at once: it recovers the
accuracy lost to skipping, and it keeps the stronger model in charge of every action
that changes the environment, which is where an agent's mistakes do the most harm.

\section{Conclusion}
A speculative cascade lets a small draft model stand in for a large target model at
many steps of a tool-using agent. We showed that its accuracy cost varies across
draft--target pairs and, when present, is carried by irreversible writes, which
confidence gates cannot tell apart from reads. \rasc{} defers drafted writes to the
target and executes confident reads directly, recovering at least 80\% of the
accuracy lost to skipping on BFCL and \taubench{} and keeping about two-thirds of the
offloads on BFCL. Because an action's type is known before it executes, reversibility
is a free signal that any speculative execution or routing system for agents can add
to its gate.

\section*{Limitations}
\rasc{} needs to know which tools write. \taubench{} and MCP provide such labels;
for BFCL, which lacks them, we derived the labels from tool names. Each main
BFCL condition is run once, whereas the \taubench{} results average three executions
per task. Our \taubench{} results establish improvement over confidence-only
cascades, but not equivalence or non-inferiority to the target-only agent at the
primary margin of 5 points. The difficulty-matched comparison is suggestive
($p=0.09$); argument length does not control all aspects of step difficulty.
Wall-clock gains depend on the draft's cost relative to the target
(Eq.~\eqref{eq:speedup}), which we measured for one locally served model pair.

\section*{Ethical Considerations}
This work studies the accuracy and cost of a speculative cascade for tool-using LLM
agents on public benchmarks (BFCL and \taubench{}), without human subjects or
personal data. Our findings are relevant to safe deployment: skipping the target
can cause wrong irreversible actions such as message sends, record edits, and
deletions, and \rasc{} reduces this risk by deferring such actions to the stronger
model. We do not foresee risks of misuse beyond those inherent to deploying
autonomous tool-using agents.

\appendix
\section{Implementation Details}
\label{app:impl}
\paragraph{Agent loops.}
We add the cascade to each benchmark's own agent: on BFCL, inside the model handler
that produces each function call; on \taubench{}, inside the LLM agent's
message-generation step. The benchmarks' system prompts, tool schemas, and
evaluation code are unchanged. On BFCL, a step whose draft request fails falls back to
the target.

\paragraph{Gate.}
At each step, the draft is sampled $K$ times at temperature 0.7. Samples are grouped
by tool name and JSON arguments with sorted keys, and text responses by their
content. With $K=3$, the unanimous, majority, and always-offload gates commit when
3, 2, or 1 samples agree; with $K=2$, both samples must agree. When the gate does not
commit, the target is queried. The \rasc{} gate additionally declines to commit a
drafted call to a write tool.

\paragraph{Write labels.}
On \taubench{}, $\Wset$ is the set of tools annotated \texttt{ToolType.WRITE}; in
retail these include \texttt{cancel\_pending\_order},
\texttt{modify\_pending\_order\_*}, and \texttt{return\_delivered\_order\_items}.
On BFCL, a tool is labeled a write if its name contains a state-changing verb such
as \texttt{post}, \texttt{send}, \texttt{edit}, \texttt{create}, \texttt{delete},
\texttt{rm}, \texttt{mv}, \texttt{book}, \texttt{cancel}, or \texttt{authenticate};
the full list will be included in the code release.

\paragraph{Controls.}
\emph{Random offload} commits the draft's action with a fixed probability matched to
the confidence gate's offload rate, independently of confidence. \emph{Placebo
protection} declines to commit a confident action with a fixed probability matched
to \rasc{}'s protection rate, independently of its type. \emph{Difficulty-matched
protection} declines to commit confident reads whose arguments are at least as long
as a threshold matched to the writes, with a probability that matches \rasc{}'s
protection rate. All controls use a fixed random seed.

\section{Full Results}
\label{app:results}
Table~\ref{tab:bfclfull} lists the main BFCL conditions, and Table~\ref{tab:tau2full}
lists the \taubench{} comparisons with their verdicts across margins.

\begin{table*}[t]
\centering\small
\setlength{\tabcolsep}{3.5pt}
\begin{tabular}{@{}llrrrrr@{}}
\toprule
Setting & Policy & Tasks & Offload (\%) & Writes (\%) & Success (\%) & $\Delta$ vs.\ target-only [90\% CI], $p$\\
\midrule
\multicolumn{7}{@{}l}{\emph{Weak target}: GPT-4.1-mini (46.0\%), draft GPT-4.1-nano}\\
\quad Unanimous & Confidence-only & 200 & 51 & 32 & 54.0 & $+8.0$\ci{+2.0}{+14.0}, 0.04\\
\quad Majority & Confidence-only & 200 & 69 & 31 & 48.0 & $+2.0$\ci{-4.5}{+8.5}, 0.71\\
\quad Always & Confidence-only & 200 & 100 & 23 & 38.5 & $-7.5$\ci{-13.5}{-1.5}, 0.06\\
\quad Unanimous rate & Random offload & 200 & 51 & 23 & 45.0 & $-1.0$\ci{-6.0}{+4.0}, 0.87\\
\midrule
\multicolumn{7}{@{}l}{\emph{Target sweep}: draft GPT-4.1-nano, unanimous gate}\\
\quad GPT-4.1 (45.0\%) & Confidence-only & 100 & 51 & 23 & 43.0 & $-2.0$\ci{-11.0}{+7.0}, 0.86\\
\quad GPT-5 (53.0\%) & Confidence-only & 200 & 50 & 33 & 56.0 & $+3.0$\ci{-2.5}{+8.5}, 0.47\\
\quad GPT-4o (68.0\%) & Confidence-only & 200 & 51 & 34 & 63.0 & $-5.0$\ci{-10.5}{+0.5}, 0.16\\
\midrule
\multicolumn{7}{@{}l}{\emph{Strong target}: Gemma-4-31B (80.0\%), draft Gemma-4-26B-A4B}\\
\quad Unanimous & Confidence-only & 200 & 66 & 31 & 72.5 & $-7.5$\ci{-12.0}{-3.0}, 0.008\\
 & Placebo & 200 & 46 & 34 & 71.5 & $-8.5$\ci{-13.0}{-4.0}, 0.005\\
 & \cellcolor{rascbg}\rasc{} & \cellcolor{rascbg}200 & \cellcolor{rascbg}44 & \cellcolor{rascbg}0 & \cellcolor{rascbg}78.5 & \cellcolor{rascbg}$-1.5$\ci{-5.0}{+2.0}, 0.63\\
\quad Majority & Confidence-only & 200 & 80 & 29 & 70.5 & $-9.5$\ci{-14.5}{-4.5}, 0.003\\
 & \cellcolor{rascbg}\rasc{} & \cellcolor{rascbg}200 & \cellcolor{rascbg}56 & \cellcolor{rascbg}0 & \cellcolor{rascbg}82.0 & \cellcolor{rascbg}$+2.0$\ci{-2.0}{+6.0}, 0.54\\
\quad $K=2$ & Confidence-only & 200 & 71 & 31 & 72.5 & $-7.5$\ci{-12.0}{-3.0}, 0.01\\
 & \cellcolor{rascbg}\rasc{} & \cellcolor{rascbg}200 & \cellcolor{rascbg}49 & \cellcolor{rascbg}0 & \cellcolor{rascbg}80.5 & \cellcolor{rascbg}$+0.5$\ci{-3.5}{+4.5}, 1.00\\
\midrule
\multicolumn{7}{@{}l}{\emph{Paired gains of \rasc{}} (strong target)}\\
\quad Unanimous & vs.\ confidence-only & 200 & & & & $+6.0$\ci{+2.0}{+10.5}, 0.036\\
\quad Unanimous & vs.\ placebo & 200 & & & & $+7.0$\ci{+3.0}{+11.0}, 0.009\\
\quad Majority & vs.\ confidence-only & 200 & & & & $+11.5$\ci{+7.0}{+16.0}, $<$0.001\\
\quad $K=2$ & vs.\ confidence-only & 200 & & & & $+8.0$\ci{+4.0}{+12.5}, 0.004\\
\bottomrule
\end{tabular}
\caption{Main BFCL multi-turn conditions. Target success rates alone are given in
parentheses. \emph{Writes}: share of offloaded steps that are writes. $\Delta$:
paired change in task success relative to the target-only agent on the same tasks
(points), except in the last block, which compares \rasc{} directly with the named
policy.}
\label{tab:bfclfull}
\end{table*}

\begin{table*}[t]
\centering\small
\setlength{\tabcolsep}{5pt}
\begin{tabular}{@{}llrcccc@{}}
\toprule
Domain & Comparison & $\Delta$ [90\% CI], $p$ & $\delta=3$ & $\delta=4$ & $\boldsymbol{\delta=5}$ & $\delta=6.5$\\
\midrule
Retail & Confidence-only $-$ target-only & $-13.5$\ci{-18.4}{-8.8}, $<$0.001 & IB & IB & \textbf{IB} & IB\\
 & \rasc{} $-$ target-only & $-1.8$\ci{-6.1}{+2.3}, 0.58 & Inc & Inc & \textbf{Inc} & PE\\
 & \cellcolor{rascbg}\rasc{} $-$ confidence-only & \cellcolor{rascbg}$+11.7$\ci{+7.0}{+16.4}, $<$0.001 & \cellcolor{rascbg}SB & \cellcolor{rascbg}SB & \cellcolor{rascbg}\textbf{SB} & \cellcolor{rascbg}SB\\
\midrule
Airline & Confidence-only $-$ target-only & $-19.0$\ci{-27.7}{-10.7}, 0.001 & IB & IB & \textbf{IB} & IB\\
 & \rasc{} $-$ target-only & $-2.0$\ci{-8.0}{+4.0}, 0.72 & Inc & Inc & \textbf{Inc} & Inc\\
 & \cellcolor{rascbg}\rasc{} $-$ confidence-only & \cellcolor{rascbg}$+17.0$\ci{+9.3}{+25.0}, 0.001 & \cellcolor{rascbg}SB & \cellcolor{rascbg}SB & \cellcolor{rascbg}\textbf{SB} & \cellcolor{rascbg}SB\\
 & Difficulty-matched $-$ target-only & $-10.7$\ci{-18.7}{-3.3}, 0.04 & IB & S & \textbf{S} & S\\
 & \rasc{} $-$ difficulty-matched & $+8.7$\ci{+1.3}{+16.0}, 0.09 & S & S & \textbf{S} & S\\
\bottomrule
\end{tabular}
\caption{\taubench{} results under three executions per task, analyzed at the task
level (task bootstrap 90\% CI; task-level permutation $p$). Verdicts follow the
90\% interval: SB/IB = superior/inferior beyond the margin, PE = practically
equivalent, S = interval excludes 0 but not the margin, Inc = interval includes 0
and crosses the margin. The primary margin is $\delta=5$.}
\label{tab:tau2full}
\end{table*}

\section{Statistical Procedure}
\label{app:stats}
For each main condition we pair per-task success with the target-only agent on the same
tasks and report the mean difference $\Delta$ in points. The 90\% confidence
interval is a percentile bootstrap over tasks ($B=10{,}000$). On BFCL, $p$-values
come from exact two-sided McNemar tests. On \taubench{}, we first average each
task's success over its three executions, which accounts for the clustering of
executions within tasks, and compute $p$-values with a two-sided paired sign-flip
permutation test over tasks (exact enumeration when at most 18 tasks are
discordant, otherwise 20{,}000 random sign flips).

Comparisons with the margin $\delta$ follow two one-sided tests at $\alpha=0.05$,
which is equivalent to checking the 90\% interval: a difference is superior
(inferior) beyond the margin if its interval lies above $+\delta$ (below
$-\delta$), and practically equivalent if its interval lies within
$[-\delta,+\delta]$. We set $\delta=5$ points as the largest change in task success
that a deployment would accept as negligible; Table~\ref{tab:tau2full} reports
verdicts for $\delta\in\{3,4,5,6.5\}$. Per \taubench{} domain, the two confirmatory
comparisons (confidence-only vs.\ target-only and \rasc{} vs.\ confidence-only) are
Holm-corrected, and all remain significant.
All four direct \rasc{} contrasts on BFCL (Table~\ref{tab:bfclfull}, last block)
remain significant at the 0.05 level after a post hoc Holm correction.

\section{Latency Measurement}
\label{app:latency}
Latency is measured on the strong-target pair, with target and draft served by
separate SGLang instances on disjoint GPUs of one node. The agent runs one
trajectory at a time, so per-step times are not inflated by client-side queuing,
and the target-only agent and the cascade are measured under the same serving load
on 50 tasks each. A target call takes $\CT\approx1.95$\,s on average. The $K=3$
draft samples are issued as one batched request and take $\CD(3)\approx2.89$\,s per
step, so $\CD(3)/\CT\approx1.48$.

\section{Data}
\label{app:data}
All tasks are in English. We use the 200 base tasks of BFCL multi-turn and the
complete base task sets of the \taubench{} retail (114 tasks) and airline (50 tasks)
domains. Both benchmarks run in simulated environments, and \taubench{}'s databases
and user profiles are synthetic~\citep{taubench2024}; neither contains real personal
data. We use the benchmarks for evaluation only; no model is trained or tuned on them.

\section{Artifacts, Licenses, and Intended Use}
\label{app:artifacts}
Table~\ref{tab:artifacts} lists the artifacts we use and their licenses. We use them
for research evaluation only, consistent with their licenses and terms, and do not
redistribute benchmark data or model weights. Our code will be released under the
MIT license.

\begin{table}[t]
\centering\small
\setlength{\tabcolsep}{3pt}
\begin{tabular}{@{}>{\raggedright\arraybackslash}p{0.35\columnwidth}>{\raggedright\arraybackslash}p{0.29\columnwidth}>{\raggedright\arraybackslash}p{0.29\columnwidth}@{}}
\toprule
Artifact & Use & License / terms\\
\midrule
BFCL multi-turn~\citep{bfcl2025} & benchmark (base multi-turn tasks, v4) & Apache 2.0\\
\taubench{}~\citep{tau2bench2025} & benchmark (retail, airline) & MIT\\
Gemma 4 (31B, 26B-A4B)~\citep{gemma4} & target, draft (local) & Apache 2.0\\
OpenAI GPT models (App.~\ref{app:compute}) & targets, drafts, user simulator (API) & OpenAI Services Agreement and Usage Policies\\
SGLang~\citep{sglang2024} & local serving & Apache 2.0\\
\bottomrule
\end{tabular}
\caption{Artifacts used in this work.}
\label{tab:artifacts}
\end{table}

\section{Models and Hyperparameters}
\label{app:compute}
We use the OpenAI API models \texttt{gpt-4.1}, \texttt{gpt-4.1-mini},
\texttt{gpt-4.1-nano}, \texttt{gpt-4o}, and \texttt{gpt-5}, whose parameter counts
are not disclosed, and the open models \texttt{gemma-4-31B-it} (30.7B parameters,
dense) and \texttt{gemma-4-26B-A4B-it} (25.2B total and 3.8B active parameters,
mixture-of-experts)~\citep{gemma4}, served with SGLang on one node with 8 NVIDIA H200
GPUs. Table~\ref{tab:hparams} lists the decoding settings.

\begin{table}[t]
\centering\small
\setlength{\tabcolsep}{4pt}
\begin{tabular}{@{}ll@{}}
\toprule
Setting & Value\\
\midrule
Draft samples $K$ & 3 (2 in the ablation)\\
Draft temperature & 0.7\\
Target temperature & 0\\
Thresholds $\theta$ ($K=3$) & 1, 2/3, 1/3\\
Gemma draft thinking mode & off\\
\taubench{} gate & unanimous, $K=3$\\
\taubench{} user simulator & GPT-4.1, temperature 0\\
\taubench{} max.\ steps / draft tokens & 100 / 512\\
\bottomrule
\end{tabular}
\caption{Decoding settings.}
\label{tab:hparams}
\end{table}

\paragraph{Compute budget.}
The local BFCL experiments account for 120 H200 GPU-hours under eight-GPU serial-equivalent accounting.
We extrapolate the recorded 50-task aggregate model-call times (1,015\,s for target-only and 1,320\,s for the cascade) linearly by task count, charging all eight GPUs throughout and using the same cascade timing for all gate settings.
The eight 200-task conditions in Table~\ref{tab:bfclfull} account for 91 GPU-hours.
The earlier seven 50-task conditions (one baseline and six cascade settings) and two 50-task latency arms contribute 20 and 5 GPU-hours, respectively, yielding 116 GPU-hours, reported as 120.
Hosted API experiments are excluded because provider-side GPU-hour accounting is unavailable.
\end{document}